\documentclass[11pt,a4paper]{article}
\usepackage{autohuman}
\hypersetup{pdftitle={AutoHuman: Automatic MetaHuman Creation from a Smartphone Video},pdfauthor={Yuxuan Han and Feng Xu}}
\begin{document}
\suppressfloats[t]
\begin{center}
{\reportheading\bfseries\fontsize{23}{28}\selectfont AutoHuman: Automatic MetaHuman\\[2pt]Creation from a Smartphone Video\par}
\vspace{16pt}
{\large Yuxuan Han\qquad Feng Xu\par}
\vspace{7pt}
{School of Software and BNRist, Tsinghua University\par}
\vspace{4pt}
{\small\href{mailto:hanyx22@mails.tsinghua.edu.cn}{hanyx22@mails.tsinghua.edu.cn}\quad\href{mailto:feng-xu@tsinghua.edu.cn}{feng-xu@tsinghua.edu.cn}\par}
\end{center}
\vspace{8pt}
\noindent\begin{minipage}{\linewidth}
\centering
\includegraphics[width=\linewidth]{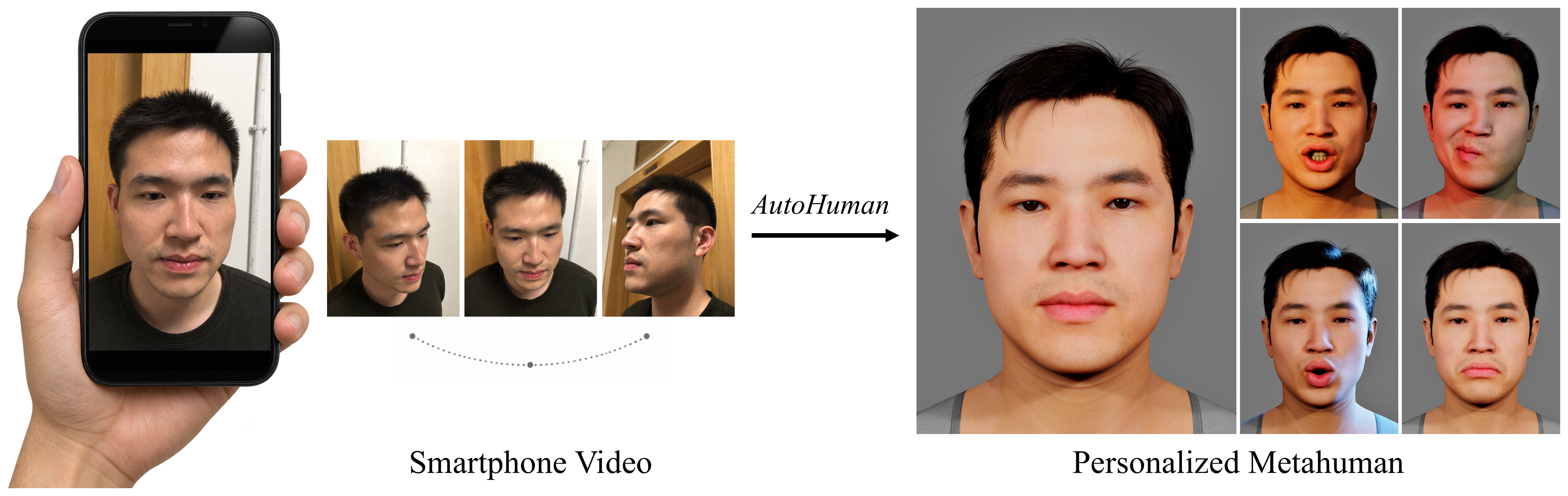}
\captionof{figure}{AutoHuman creates a personalized MetaHuman from a smartphone video captured in the wild. The resulting character can be animated and rendered under different lighting conditions.}
\label{fig:teaser}
\end{minipage}
\par\vspace{8pt}
\begin{abstractbox}
Creating a personalized MetaHuman from a smartphone video typically requires substantial manual work and carefully controlled lighting during capture.
We present \textbf{AutoHuman}, a fully automatic pipeline that reconstructs personalized geometry and material maps from a single smartphone video captured in the wild.
By integrating illumination removal, reconstruction, and MetaHuman creation into a unified workflow, \textbf{AutoHuman} reduces manual effort and relaxes lighting requirements, making personalized digital human creation more accessible and scalable.
Our code is available at \href{https://yxuhan.github.io/AutoHuman/index.html}{https://yxuhan.github.io/AutoHuman/index.html}.

\end{abstractbox}
\vspace{5pt}
\section{Introduction}
\label{sec:introduction}

MetaHuman provides a framework for creating realistic digital humans with standardized geometry, materials, and animation rigs for Unreal Engine. It supports applications in game development, virtual production, and the metaverse. Creating a personalized MetaHuman from a smartphone video allows users to build avatars that resemble them for social interaction and other immersive experiences.

Many YouTube tutorials guide users through creating their own MetaHumans~\citep{keentools2026metahuman,tayebi2025metahuman,krjukov2026realityscan,baddecisions2023metahuman}. These workflows, however, require substantial manual work in geometry reconstruction, identity fitting, and material preparation. They also typically require input images without pronounced facial highlights or shadows, as these lighting effects can become baked into the reconstructed textures. These requirements make the process difficult for inexperienced users and limit its use in everyday capture settings.

We present \textbf{AutoHuman}, a fully automatic pipeline that creates a personalized MetaHuman from a single smartphone video captured in the wild. It reconstructs detailed facial geometry, solves the MetaHuman Identity, and recovers reflectance maps in a unified workflow that automates coordination between individual tools. It also removes illumination effects, reducing the need to avoid facial shadows and highlights during capture. We release the code as open source to support further development.

\section{System Overview}
\label{sec:system_overview}

AutoHuman automatically creates a personalized MetaHuman from a single smartphone video.
We first preprocess the video (Section~\ref{sec:video_preprocessing}), then personalize the character's geometry (Section~\ref{sec:geometry_reconstruction}) and appearance (Section~\ref{sec:appearance_reconstruction}).
Finally, we assemble the personalized character in Unreal Engine.

\section{Video Preprocessing}
\label{sec:video_preprocessing}

Given a smartphone video captured in the wild, we sample frames and extract masks for subsequent geometry and appearance personalization.

\subsection{Frame Sampling}
We use FFmpeg\footnote{\url{https://ffmpeg.org/}} to uniformly sample 80 frames from the raw video. Each frame is resized so that its longest side is 960 pixels while preserving its aspect ratio.

\subsection{Masks for Reconstruction}
\begin{figure}[t]
  \centering
  \includegraphics[width=\linewidth]{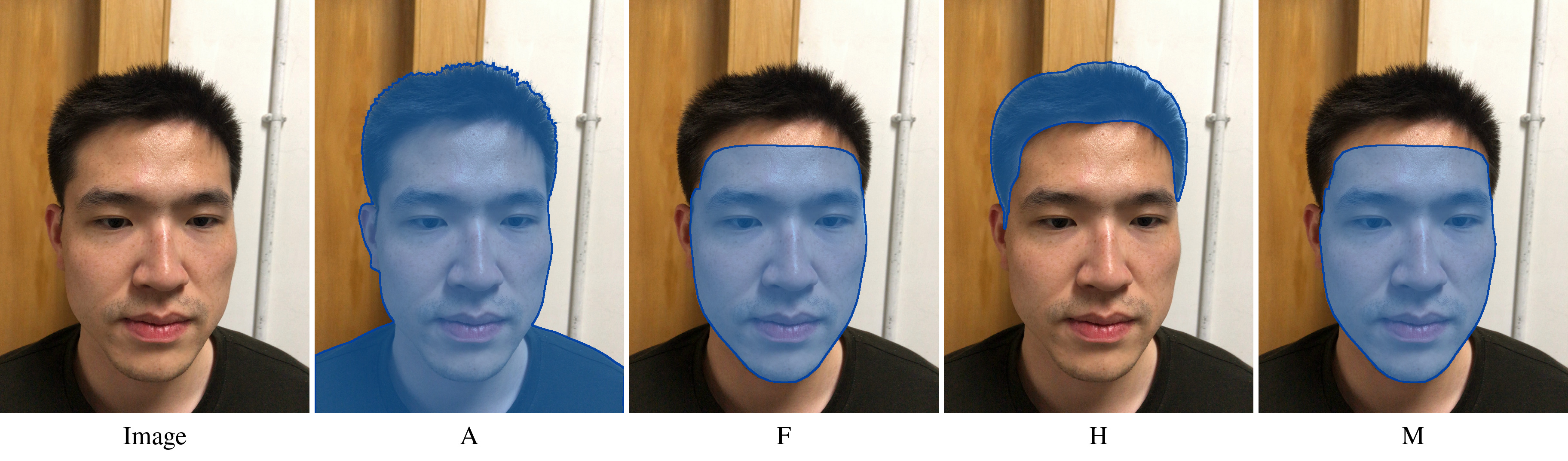}
  \caption{Illustrations of reconstruction masks. From left to right: the input image, foreground alpha mask $A$, face mask $F$, hair mask $H$, and reconstruction mask $M=A\cdot F\cdot(1-H)$. Mask regions are shown as blue overlays.}
  \label{fig:reconstruction_masks}
\end{figure}

We apply DAViD~\citep{saleh2025david} to each sampled frame to obtain a foreground alpha mask $A$, separating the person from the background.
Then, we use RealDenseFace~\citep{li2026realdenseface} to fit FLAME~\citep{li2017flame} and project its facial region into each frame to obtain a face mask $F$, excluding the ears, scalp, and neck region. 
We next extract the hair region using Facer~\citep{zheng2022farl} to obtain a hair mask $H$. 
The reconstruction mask is $M=A\cdot F\cdot(1-H)$.
Figure~\ref{fig:reconstruction_masks} illustrates these masks overlaid on a sampled video frame.

\section{MetaHuman Geometry Personalization}
\label{sec:geometry_reconstruction}

\begin{figure}[t]
  \centering
  \includegraphics[width=\linewidth]{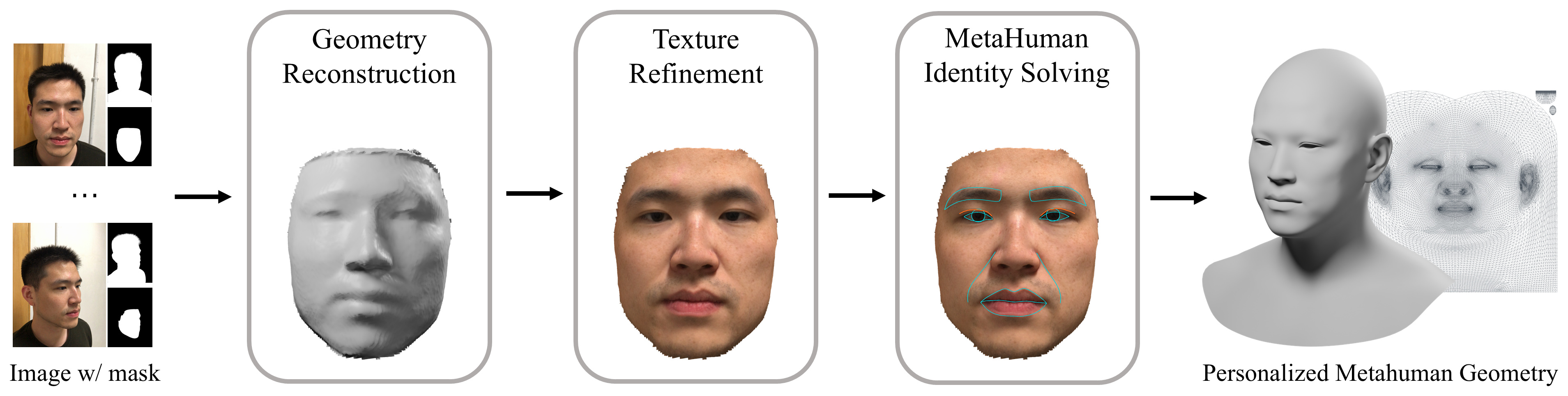}
  \caption{Illustration of MetaHuman geometry personalization. The pipeline reconstructs facial geometry, refines its texture, and solves the MetaHuman Identity to obtain personalized geometry with the MetaHuman topology.}
  \label{fig:geometry_pipeline}
\end{figure}

Given the sampled frames and masks, we reconstruct facial geometry and refine its texture. We then solve the MetaHuman Identity to obtain a personalized mesh with the MetaHuman topology. Figure~\ref{fig:geometry_pipeline} outlines this pipeline.

\subsection{Geometry Reconstruction}
We first estimate camera intrinsics and poses from the 80 sampled frames using COLMAP~\citep{schoenberger2016sfm}, with alpha masks $A$ restricting feature extraction to the foreground.
Using the calibrated cameras and reconstruction masks $M$ from Section~\ref{sec:video_preprocessing}, we optimize a 2D Gaussian Splatting (2DGS)~\citep{huang2024gaussians} representation and extract a detailed facial mesh $\mathcal{G}$.
To align $\mathcal{G}$ with the canonical space required by the MetaHuman Identity solver, we detect 2D facial landmarks in the sampled frames and fit FLAME~\citep{li2017flame} across views by jointly optimizing shape, expression, scale, and head pose to minimize landmark reprojection error.
The estimated scale, rotation, and translation are then used to transform $\mathcal{G}$ into canonical space.

\subsection{Texture Refinement}
The MetaHuman Identity solver detects facial landmarks in a frontal image rendered from the textured mesh.
The 2DGS mesh $\mathcal{G}$ contains per-vertex colors, but their limited detail makes facial landmarks harder to detect and reduces the accuracy of Identity solving.
To obtain a high-resolution texture for $\mathcal{G}$, we follow STFR~\citep{hanstfr} and optimize a volumetric texture field that maps 3D surface positions to RGB colors using the multiresolution hash encoding of Instant-NGP~\citep{mueller2022instant}.
We render the textured mesh from a frontal orthographic view in canonical space, then project the rendered image back onto $\mathcal{G}$ to texture the surface visible from that view.
The comparison with the original 2DGS mesh in Figure~\ref{fig:texture_refinement} shows a clear improvement in texture sharpness.

\subsection{MetaHuman Identity Solving}
We use the MetaHuman plugin to detect facial landmark curves in a frontal rendering of the textured mesh.
Reconstruction quality around the eyes strongly affects the subject's likeness.
We therefore train an eye-crease curve detector on an internal dataset and use its predictions alongside the MetaHuman landmark curves to constrain Identity solving.
Figure~\ref{fig:eye_crease} compares the identities solved using the MetaHuman landmark curves alone and with our additional eye-crease curves.
The comparison shows that the additional constraints improve facial fidelity and produce a closer likeness to the real subject.
We export the resulting mesh $\mathcal{T}$ with the MetaHuman topology and native UVs, then align it with the calibrated views for subsequent appearance reconstruction.

\section{MetaHuman Appearance Personalization}
\label{sec:appearance_reconstruction}

Given the video frames and personalized MetaHuman geometry, we first select skin color and iris appearance. We then apply bald editing and delighting to the frames before reconstructing reflectance maps in the character's UV space.

\subsection{Skin and Iris Appearance Selection}
\label{sec:appearance_reconstruction:skin_iris}
We use Qwen3.5-9B~\citep{qwen2026qwen35} to select skin color and iris appearance based on the captured photographs.
The selected skin color determines the overall color tone of the diffuse albedo estimated in the subsequent stage, while the iris parameters control the character's eye appearance.

\begin{figure}[!t]
  \centering
  \includegraphics[width=\linewidth]{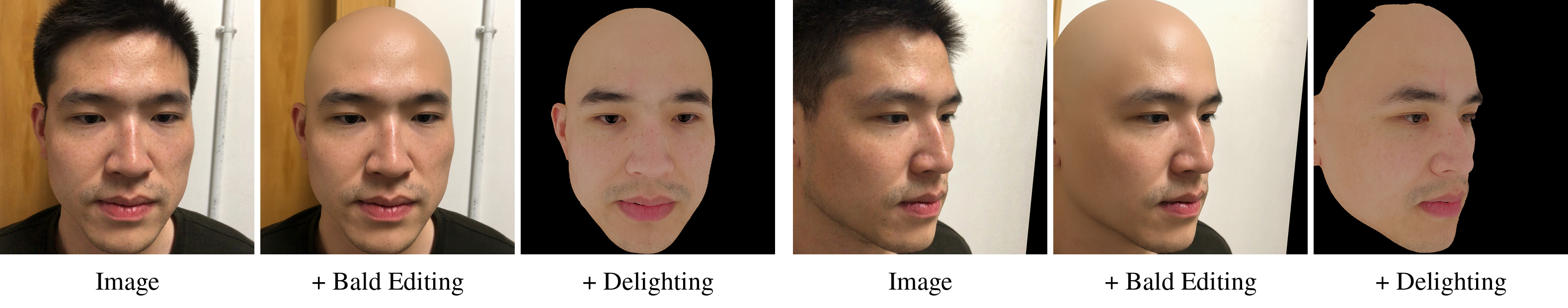}
  \caption{Illustration of image preprocessing. Each group shows input, bald-edited, and delighted images.}
  \label{fig:image_preprocessing}
\end{figure}

\begin{figure}[!t]
  \centering
  \includegraphics[width=\linewidth]{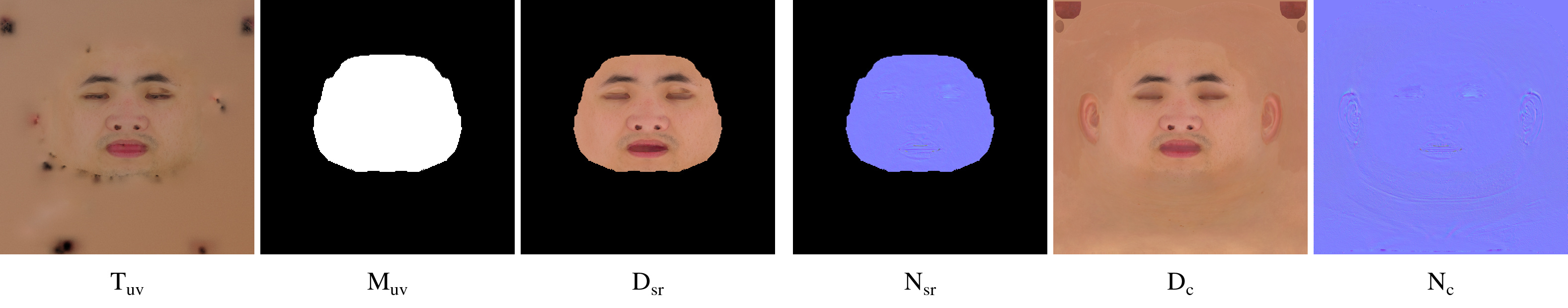}
  \caption{Illustration of material reconstruction. From left to right: UV texture $T_{uv}$, binary valid mask $M_{uv}$, super-resolved diffuse and normal maps $D_{\mathrm{sr}}$ and $N_{\mathrm{sr}}$, and completed diffuse and normal maps $D_{\mathrm{c}}$ and $N_{\mathrm{c}}$.}
  \label{fig:material_reconstruction}
\end{figure}

\subsection{Image Preprocessing}
\label{sec:appearance_reconstruction:image}
\begin{figure}[!t]
  \setlength{\abovecaptionskip}{5pt}
\centering
  \includegraphics[width=\linewidth]{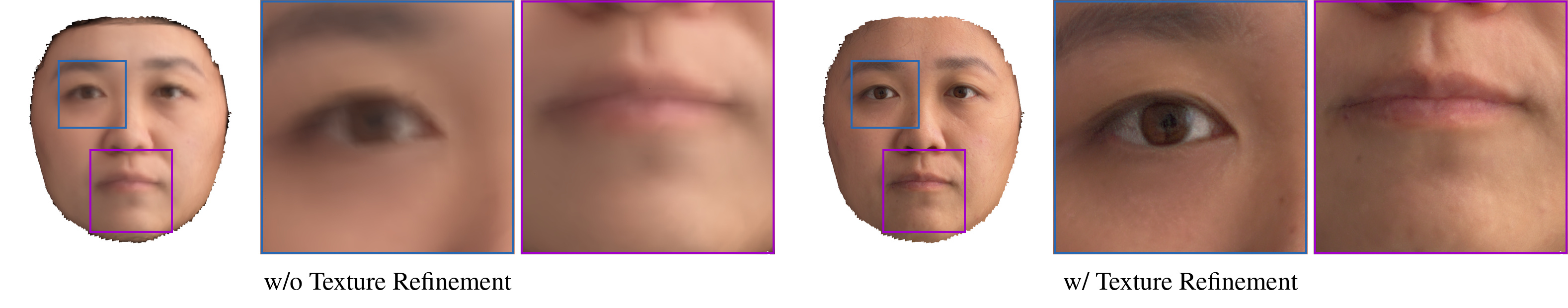}
  \caption{Effect of texture refinement. Each group shows a frontal rendering and closeups of the eye and mouth regions, without (left) and with (right) texture refinement.}
  \label{fig:texture_refinement}
\vspace{2pt}
\centering
  \includegraphics[width=\linewidth]{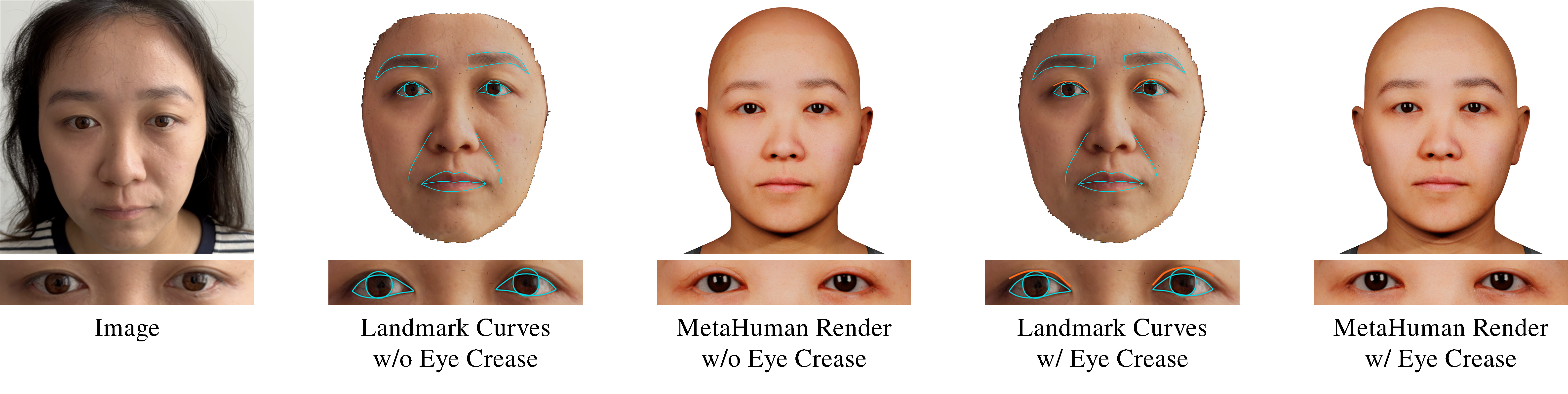}
  \caption{Effect of eye-crease constraints. From left to right: a captured image, landmark curves and a MetaHuman rendering without eye-crease constraints, and landmark curves and a MetaHuman rendering with eye-crease constraints. The additional eye-crease curves are shown in orange.}
  \label{fig:eye_crease}
\vspace{2pt}
\centering
  \includegraphics[width=\linewidth]{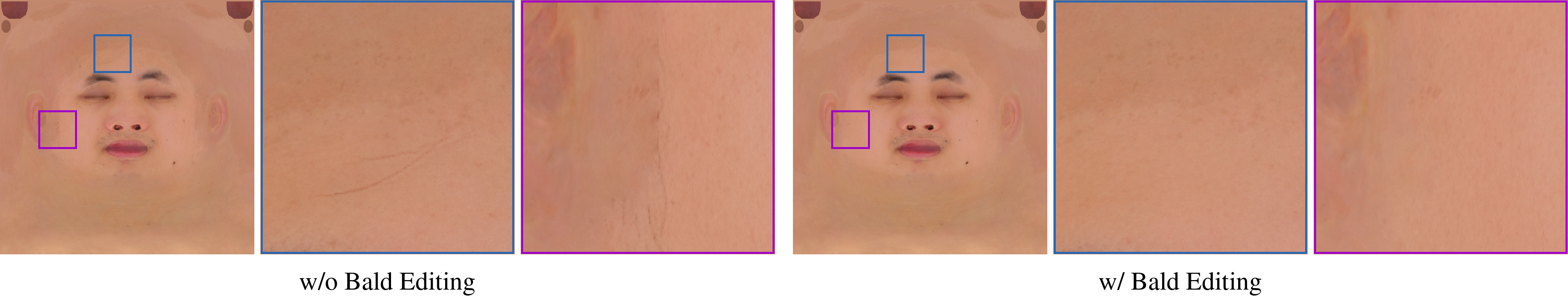}
  \caption{Effect of bald editing. Each group shows a diffuse texture map and closeups of the forehead and side-face regions, without (left) and with (right) bald editing.}
  \label{fig:bald_editing}
\end{figure}

\paragraph{Bald Editing}
We find that some hair strands are missed by the hair mask $H$ and would remain in the reconstructed reflectance maps, degrading visual quality.
To address this issue, we apply Qwen-Image-Edit~\citep{wu2025qwenimage} to the selected frames to produce bald images.
The edited images retain their original dimensions, and we use the original camera calibration for subsequent reconstruction.
Figure~\ref{fig:bald_editing} illustrates the effect of bald editing on the reconstructed diffuse maps.

\paragraph{Delighting}
We apply OpenDelight~\citep{han2026opendelight} to remove shadows and highlights from the bald-edited images.
The resulting images provide color observations for subsequent material estimation.
Figure~\ref{fig:image_preprocessing} shows the input, bald-edited, and delighted images for two views.

\subsection{Material Reconstruction}

\paragraph{UV Texture and Valid Mask}
We use the solved MetaHuman mesh $\mathcal{T}$ and calibrated cameras to optimize a texture $T_{uv}$ from the preprocessed images described in Section~\ref{sec:appearance_reconstruction:image}.
The texture is defined in the character's native UV space.
The per-view reconstruction masks $M$ and surface visibility jointly determine the valid UV mask $M_{uv}$.
The resulting texture and mask are shown in the first two panels of Figure~\ref{fig:material_reconstruction}.

\paragraph{Diffuse and Normal Estimation}
Following WildCap~\citep{han2026wildcap} and DoRA~\citep{han2025dora}, we jointly estimate diffuse and normal maps at 1K resolution from $T_{uv}$.
The estimation uses a patch-level diffusion prior trained on the MetaHuman UV layout and photometric constraints within the valid observation region defined by $M_{uv}$.
We initialize the diffuse map to the selected skin color and use a fixed normal map to initialize the normals.
To preserve the selected skin tone, we rescale the estimated diffuse map independently for each color channel so that its mean color within the valid region matches the skin color selected in Section~\ref{sec:appearance_reconstruction:skin_iris}.
We then train a six-channel RCAN~\citep{zhang2018rcan} to jointly upsample the diffuse and normal maps by a factor of four, producing 4K maps $D_{\mathrm{sr}}$ and $N_{\mathrm{sr}}$ (Figure~\ref{fig:material_reconstruction}, third and fourth panels).

\paragraph{Material Completion}
We search a material database for a diffuse map that matches the observed region, then use the associated diffuse and normal maps to complete unobserved regions.
We merge the diffuse maps using Poisson blending~\citep{perez2003poisson} and blend and renormalize the normals near the observation boundary.
We denote the completed diffuse and normal maps by $D_{\mathrm{c}}$ and $N_{\mathrm{c}}$ (Figure~\ref{fig:material_reconstruction}, last two panels).

\newpage

\section{Experiments}
\label{sec:experiments}

\subsection{Evaluations}
\paragraph{Ablation Study on Texture Refinement}
We compare renderings of the textured meshes with and without texture refinement.
Figure~\ref{fig:texture_refinement} shows that texture refinement improves texture sharpness and preserves finer facial details.
We also empirically observe that texture refinement improves landmark detection accuracy, leading to better Identity solving results.

\paragraph{Ablation Study on Eye-Crease Detection}
We compare Identity solving using the MetaHuman landmark curves alone and with our additional eye-crease curves.
Figure~\ref{fig:eye_crease} shows that the additional constraints produce an eye appearance closer to that of the subject.

\paragraph{Ablation Study on Bald Editing}
We compare material reconstruction with and without bald editing.
Figure~\ref{fig:bald_editing} shows that bald editing reduces residual hair artifacts in the reconstructed material maps.

\subsection{Results}
\begin{figure}[p]
  \centering
  \includegraphics[width=\linewidth]{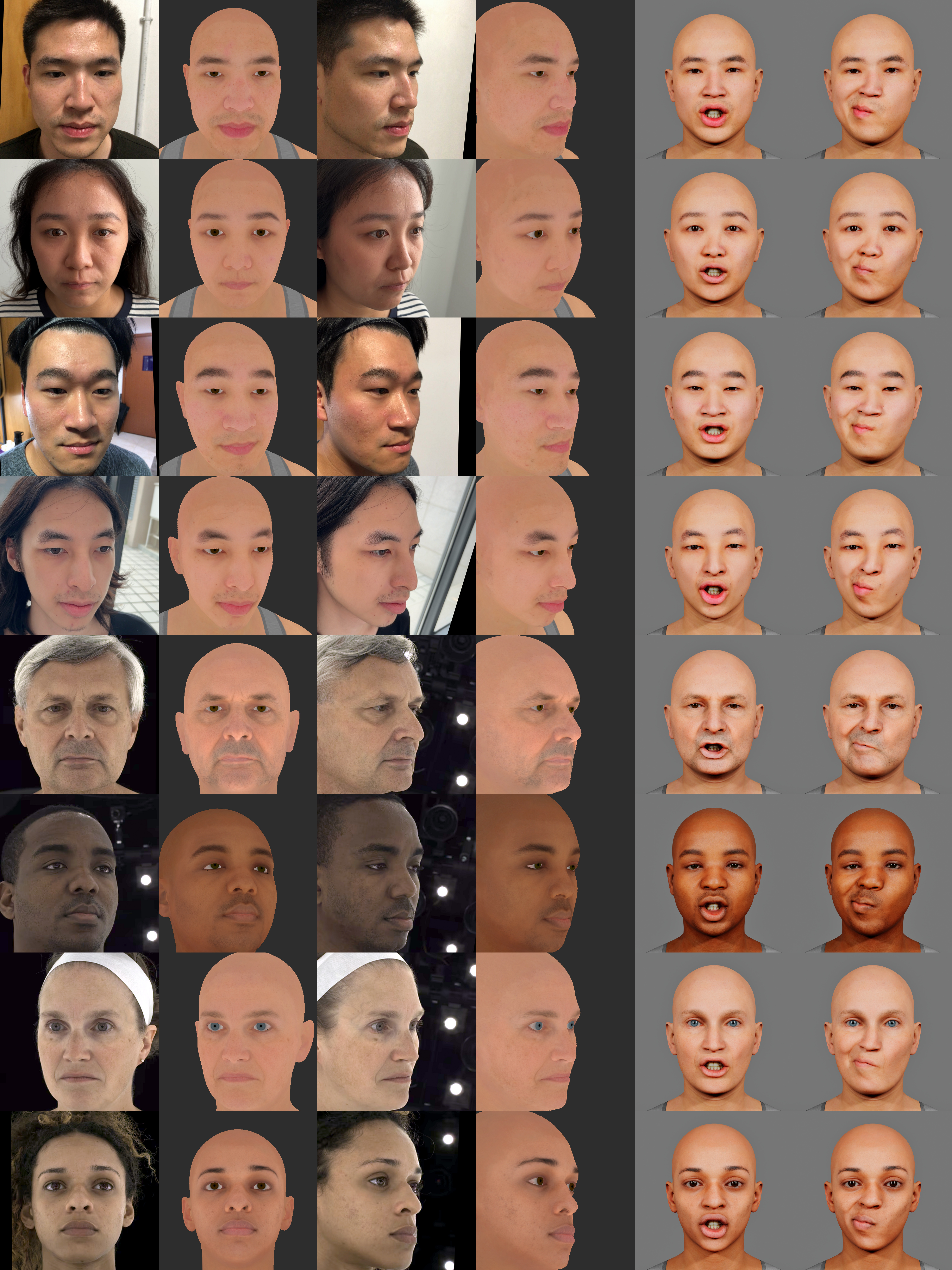}
  \caption{Results on eight subjects. The top four rows show subjects from our own video captures; the bottom four show subjects from Ava256. The first four columns pair frontal and side-view photographs with unlit MetaHuman Base Color renderings using the same camera parameters. The last two columns show each character animated with the same two expressions.}
  \label{fig:eight_subject_results}
\end{figure}

We evaluate AutoHuman on four videos captured in the wild and four subjects from Ava256~\citep{martinez2024codec}.
Figure~\ref{fig:eight_subject_results} pairs captured images with personalized MetaHumans rendered using the same camera parameters and shows two expressions per subject.
The full pipeline runs automatically and takes approximately 50 minutes per subject.

\clearpage
\section{Discussion}
\label{sec:discussion}

\paragraph{Acceleration}
Reducing processing time is an important direction for future work.
VGGTFace~\citep{ming2026vggtface} and UVFaceFusion (VGGTFace v2)~\citep{ming2026uvfacefusion} enable fast reconstruction of facial geometry with consistent topology from multi-view images.
Integrating these methods into AutoHuman could accelerate geometry reconstruction and reduce overall processing time.

\paragraph{Reconstruction Completeness}
Our current pipeline focuses on facial geometry and appearance.
Reconstructing personalized hair and teeth would enable more complete digital humans.
Promising directions include strand-based hair reconstruction with Gaussian Haircut~\citep{zakharov2024gaussianhaircut} and personalized teeth reconstruction with MonoTeeth~\citep{zheng2026monoteeth} from captured images.

\paragraph{Additional Eye Constraints}
Accurate reconstruction of the eye region is crucial for perceived identity and realism.
Although our automatically detected eye-crease curves improve the reconstructed eye appearance, they capture only part of the eye structure.
Future work could incorporate additional eye-region constraints supported by MetaHuman, such as under-eye bag curves, to further improve likeness.

\paragraph{Animation Realism}
Our current pipeline relies on the default MetaHuman rig for animation, which may not reproduce how a specific person performs a given expression.
Capturing additional facial expressions and using these scans to refine the character's facial rig is a direction for future work.
This could improve the realism of facial animation and better preserve the subject's likeness across expressions.

\par\bigskip
\bibliographystyle{plainnat}
\bibliography{references}
\end{document}